\documentclass{article}

\usepackage{microtype}
\usepackage{graphicx}
\usepackage{booktabs} 
\usepackage{multirow}

\usepackage{hyperref}

\usepackage[preprint]{icml2027}

\usepackage{amsmath}
\usepackage{amssymb}
\usepackage{mathtools}
\usepackage{amsthm}

\usepackage[capitalize,noabbrev]{cleveref}

\theoremstyle{plain}

\theoremstyle{definition}

\theoremstyle{remark}

\usepackage[textsize=tiny]{todonotes}

\icmltitlerunning{Learning Progressive Frame Compression in Speech Encoders}

\begin{document}

\twocolumn[
  \icmltitle{Learning Progressive Frame Compression in Speech Encoders}



  \icmlsetsymbol{equal}{*}

  \begin{icmlauthorlist}
    \icmlauthor{Hosein Mohebbi}{uva}
    \icmlauthor{Grzegorz Chrupa\l{}a}{tilburg}
    \icmlauthor{Willem Zuidema}{uva}
    \icmlauthor{Ivan Titov}{uva,edinburgh}
  \end{icmlauthorlist}

  \icmlaffiliation{uva}{ILLC, University of Amsterdam.}
  \icmlaffiliation{tilburg}{CSAI, Tilburg University.}
  \icmlaffiliation{edinburgh}{ILCC, School of Informatics, University of Edinburgh} 

  \icmlcorrespondingauthor{Hosein Mohebbi}{h.mohebbi@uva.nl}

  \icmlkeywords{Adaptive Compute, Efficient Inference, Model Compression, Speech Recognition, Speech Translation}

  \vskip 0.3in
]



\printAffiliationsAndNotice{}  

\begin{abstract}
Speech encoders process long sequences of audio frames, making inference costly even for relatively small models. Neighbouring frames often carry redundant information, and as representations become contextualised across layers, even initially informative frames may become redundant. We investigate learned frame compression in pretrained speech encoders. We progressively shorten the sequence by either pruning individual frame representations or merging neighbouring ones. We train these decisions jointly with the downstream task using a sparsity objective and cumulative masking to exclude removed frames from subsequent layers. We evaluate multilingual speech recognition with Whisper-small and Qwen3-ASR and speech translation with Whisper-small. Both policies improve task performance and reduce latency relative to encoder depth reduction. Learned merging also consistently outperforms similarity-based merging on both tasks. Pruning achieves lower latency, while merging learns to compress earlier and generally preserves performance better at comparable sparsity. We also analyse which frames the models retain. Silence is compressed early. Surprisingly, consonant frames are removed more frequently than vowel frames, despite vowels typically exhibiting slower acoustic changes. This suggests that learned compression decisions reflect more than local acoustic redundancy.
\end{abstract}

\section{Introduction}
\label{sec:intro}

\begin{figure}[t]
    \centering
    \includegraphics[width=\columnwidth]{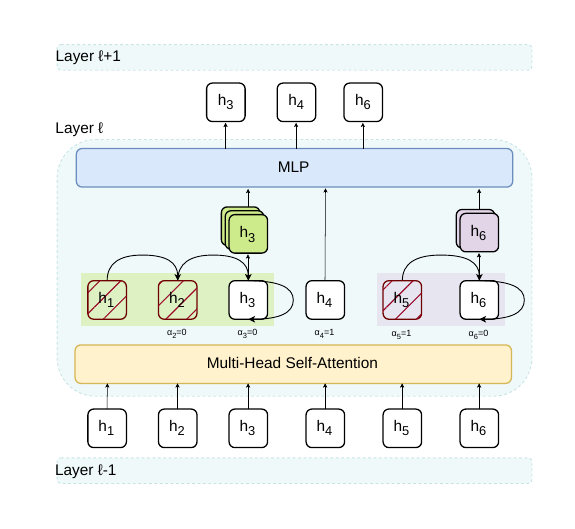}
    \caption{
    Adaptive frame merging within a speech encoder layer at inference time.
A learned gate $\alpha_t=1$ starts a new group, while $\alpha_t=0$ merges frame $t$ with the preceding group.
Each group is represented by a weighted average of its members, stored at its final position.
In this example, six representations are reduced to three, at positions $3$, $4$ and $6$.
Layer normalization and residual connections are omitted for simplicity.}
    \label{fig:diagram_inference_merging}
\end{figure}

Even relatively small speech encoders can be computationally expensive because they process long sequences of audio frames.
Whisper \citep{Radford2022RobustSR}, for example, represents $30$ seconds of audio using $1500$ frames.
In standard encoders, all layers process the sequence at the same temporal resolution.
The cost of self-attention grows quadratically with sequence length, while feed-forward computation grows linearly.
Longer encoder outputs can also increase decoding costs, either through cross-attention, as in Whisper, or through audio tokens passed to the decoder, as in Qwen3-ASR \citep{Team2026Qwen3ASRTR}.
Reducing this computation is especially important for speech applications that require low latency or run on devices with limited computational resources.

Speech representations also offer opportunities for compression.
Neighbouring frames often contain redundant information, but the degree of redundancy varies across an utterance.
For example, silence and slowly changing speech segments may require fewer representations than regions with rapid acoustic changes.
The earlier we remove a frame, the more computation we save.
Yet as representations become contextualised across layers, information initially associated with one frame may become available in others.
A frame that is important in the first few layers may thus become redundant later on.
Can we learn \emph{which} frames to remove and \emph{when} to remove them?

A-ToMe \citep{li23i_interspeech} progressively shortens the sequence within a speech encoder by merging neighbouring frames with similar attention keys.
Yet a frame need not be similar to its neighbours to be redundant, since the information it carries may already be distributed across several other frames.
We therefore propose to learn compression decisions directly from the downstream task.

We consider two compression policies, both applied after self-attention.
\emph{Pruning} removes selected frame representations, reducing subsequent computation with little additional overhead.
\emph{Merging} averages neighbouring representations, retaining contributions from all frames in the group (\cref{fig:diagram_inference_merging}). 
This makes merging more expensive than pruning, but may allow the model to compress earlier.
Both policies shorten the sequence processed by subsequent encoder layers and the decoder.\footnote{\ificmlshowauthors Code is publicly available at \url{https://github.com/hmohebbi/progressive_frame_compression}.\else Code will be made publicly available.\fi}

We use Hard Concrete gates \citep{louizos2018learning} to learn discrete compression decisions, jointly fine-tuning the model with a sparsity penalty.
Our merging operation draws on Dynamic Memory Compression (DMC) \citep{pmlr-v235-nawrot24a}, which learns to compress the key--value cache within each layer while retaining a hidden representation for every input token. 
In our setting, compression decisions at one layer change the sequence on which subsequent decisions are made. At inference, we physically remove frames from the sequence.
During training, however, these frames still occupy positions in fixed-size tensors.
Consider, for example, \cref{fig:diagram_inference_merging}.
Once frames $5$ and $6$ have been merged, the representations at positions $4$ and $6$ become neighbours and should themselves be eligible for merging at the next layer.
Simply masking position $5$ in self-attention would still allow its gate to prevent this merge.
We track which frames survive across layers and use their cumulative survival weights both to mask attention and to merge neighbouring representations.

We evaluate both policies on multilingual automatic speech recognition (ASR) with Whisper-small \citep{Radford2022RobustSR} and Qwen3-ASR \citep{Team2026Qwen3ASRTR}, and on speech translation with Whisper-small.
At comparable mean encoder sparsity, both policies achieve lower word error rates (WER) and higher BLEU scores than the depth-reduction baselines, LayerDrop \citep{Fan2020Reducing} and distillation \citep{Hinton2015DistillingTK,chang2022distilhubert}.
Learned merging also consistently outperforms similarity-based merging with A-ToMe on both metrics.
On Whisper-small, merging removes an average of $50\%$ of frames across encoder layers while achieving a WER of $15.10\%$, compared with $16.68\%$ for the original (uncompressed) model.

In both models, merging tends to start earlier in the network, while pruning often removes many frames in a single layer.
At comparable mean sparsity, merging generally preserves task performance better, while pruning yields larger speedups.
On Qwen3-ASR, pruning at approximately $10\%$ mean encoder sparsity reduces time to first token by $25\%$ with little change in WER ($9.73\%$ vs.\ $9.66\%$).

Because compression decisions are learned rather than prescribed, we can also examine which representations the model decides to retain.
Speech provides a useful setting for this analysis because we can align frames with phonetic categories and relate compression decisions to properties of the acoustic signal.
We find that silence is compressed early and heavily, as might be expected.
More surprisingly, consonant frames are removed more frequently than vowel frames.
If compression were driven primarily by local acoustic redundancy, we might expect the opposite, since vowels tend to change more slowly over time.

One possibility is that, by the time a consonant frame is removed, self-attention has already distributed information about the consonant across other frames.
Interestingly, the preference for retaining vowel frames also resembles findings from human speech perception, where vowels contribute more than consonants to intelligibility in sentences \citep{cole1996contribution,kewleyport2007contribution}.

Our main contributions are as follows.
\begin{itemize}
    \item We develop a method for learning progressive frame pruning and merging in pretrained speech encoders. Our training formulation accounts for how earlier decisions change which frames survive and which become neighbours.
    \item We evaluate both policies on multilingual ASR and speech translation, showing that they improve the quality--latency trade-off over encoder depth reduction and similarity-based merging.
    \item We show that merging tends to begin earlier in the network than pruning and that both policies preferentially retain vowel frames over consonant frames.
\end{itemize}

\section{Related Work}
\label{sec_related}

\textbf{Frame reduction in speech models.} 
Speech encoders can reduce temporal resolution according to a predefined schedule \citep{burchi2021efficient,kim2022squeezeformer,yao2024zipformer} or learn to skip frames based on the input \citep{zhang2019trainable}.
Other methods shorten the sequence only after the speech encoder.
\citet{zhang-etal-2020-adaptive} use the Hard Concrete gates of L0Drop \citep{zhang2021sparsifying} to select which ASR encoder outputs to pass to a translation encoder.
AdaTS \citep{sannigrahi26_interspeech} merges similar consecutive outputs before passing them to a language model.

Within the encoder, \citet{someki2025contextaware} learn to skip self-attention or feed-forward modules for entire utterances.
\citet{Someki2025ContextDrivenDP} extend this approach to individual frames.
They restore the original sequence length after each module, so a frame skipped by one module can still be processed by the next.

Merging frames within the encoder shortens the sequence for all subsequent layers.
\citet{gaido2021ctc} average consecutive frames assigned the same label by an intermediate CTC classifier.
Like our method, A-ToMe \citep{li23i_interspeech} can merge groups of frames formed at earlier layers.
A-ToMe merges adjacent pairs whose similarity exceeds a threshold or, in the variant we evaluate, a fixed proportion of the most similar pairs.
Our merging policy learns where to place group boundaries from the downstream task loss and a sparsity penalty.

\textbf{Token reduction in text Transformers.} 
PoWER-BERT \citep{pmlr-v119-goyal20a} and AdapLeR \citep{modarressi-etal-2022-adapler} progressively eliminate tokens using attention weights and estimates of gradient-based saliency, respectively.
TR-BERT \citep{ye-etal-2021-tr} learns token selection policies through reinforcement learning. Like our pruning approach, Transkimmer \citep{guan2022transkimmer} learns layerwise pruning decisions jointly with the downstream task and simulates token removal during training by masking attention. However, it forwards pruned representations directly to the encoder output, preserving the original sequence length, whereas our approach also reduces the number of representations passed to the decoder.

\citet{nawrot-etal-2023-efficient} pool variable-length segments and later restore the original sequence length through upsampling. Dynamic Memory Compression \citep{pmlr-v235-nawrot24a} learns to merge consecutive key--value pairs within individual attention heads. Our merging policy operates on frame representations, progressively shortening the sequence across encoder layers.

\section{Progressive Frame Compression}
\label{sec_method}

Let $H^{(\ell)} = (\mathbf{h}_1^{(\ell)}, \dots, \mathbf{h}_{T_\ell}^{(\ell)}) \in \mathbb{R}^{T_\ell \times D}$ denote the sequence of frame representations entering encoder layer $\ell \in \{1,\dots,L\}$, where $D$ is the hidden dimension and $T_\ell$ is the sequence length.
As we progressively shorten the sequence, $T=T_1\ge T_2\ge\dots\ge T_{L+1}$, where $T_{L+1}$ is the number of frames passed to the decoder.
We first describe how frames are pruned or merged at inference time (\cref{sec:inference}) and then explain how we learn these decisions using fixed-size tensors during training (\cref{sec:training}).

\subsection{Inference}
\label{sec:inference}

We compress the sequence after self-attention and before the feed-forward network.
Each frame can thus incorporate information from other frames before compression, and the feed-forward network already operates on the shorter sequence.

Let $\mathbf{r}_t^{(\ell)}$ denote the representation of frame $t$ after self-attention, including the residual connection.
We obtain a scalar gate $\alpha_t^{(\ell)}\in[0,1]$ from the last dimension of $\mathbf{r}_t^{(\ell)}$, without introducing a separate prediction network (see \cref{app:compression_details} for details).
We omit the layer index below for clarity.

\paragraph{Pruning.}
The gate $\alpha_t$ determines whether frame $t$ is retained.
If $\alpha_t=0$, we remove the frame.
Otherwise, we retain it and scale its representation by $\alpha_t$.

\paragraph{Merging.}
Here, $\alpha_t$ controls the boundary \emph{before} frame $t$.
Consider first the case of binary gates.
The first frame starts a group.
For each subsequent frame, $\alpha_t=1$ starts a new group and $\alpha_t=0$ adds the frame to the preceding group.
In \cref{fig:diagram_inference_merging}, for example, $\alpha_5=1$ and $\alpha_6=0$, so frame $5$ starts a group, but it is position $6$ that survives.
Each group $G$ is represented at its final position by the weighted average
\begin{equation}
    \tilde{\mathbf r}_G =
    \frac{\sum_{t\in G} w_t\mathbf r_t}
         {\sum_{t\in G} w_t}.
    \label{eq:inference_merge}
\end{equation}
The weights $w_t$ are initially one and reflect each frame's cumulative survival across preceding layers (\cref{sec:training}).

For intermediate gate values ($0<\alpha_t<1$), we interpolate between starting a new group and extending the preceding one.
Specifically, we retain the preceding representation while carrying a fraction $1-\alpha_t$ of its accumulated weight into the running average at $t$ (\cref{eq:merging} in \cref{app:compression_details}).
More generally, each position except the last survives if and only if the \emph{next} frame's gate is positive. The last position always survives.

Under either policy, removed positions do not reappear in subsequent layers.
The decoder accesses the final sequence through cross-attention in Whisper or as a prefix of audio tokens in Qwen3-ASR.

\subsection{Training}
\label{sec:training}

\subsubsection{Learning when to compress}

Making a gate arbitrarily small does not save any computation.
Only when it reaches zero do we remove a frame (pruning) or a boundary between frames (merging).
We would therefore like to minimise the number of nonzero gates while preserving performance on the downstream task.

Since the number of nonzero gates is not differentiable, we use a stochastic relaxation \citep{louizos2018learning}.
We draw each gate from a Hard Concrete distribution parameterised by the last dimension of the corresponding frame representation.
This distribution assigns positive probability to both zero and one, yet allows us to backpropagate through the sampling process.
For a given frame representation $\mathbf r_t^{(\ell)}$, we can compute the probability of a nonzero gate in closed form.

At each layer $\ell$, we sum these probabilities over the set $\mathcal C_\ell$ of candidate positions in the batch, excluding padding and frames removed by earlier decisions.
We normalise by the number of frame--layer pairs in the uncompressed batch, giving the sparsity penalty
\begin{equation}
\mathcal L_{\mathrm{Sparsity}} =
\frac{1}{LN\bar T}\sum_{\ell=1}^{L}
\sum_{t\in\mathcal C_\ell}
P\bigl(\alpha_t^{(\ell)}>0 \mid \mathbf r_t^{(\ell)}\bigr),
\label{eq:sparsity_loss}
\end{equation}
where $N$ is the batch size and $\bar T$ the mean number of non-padding input frames.
We fine-tune the model to minimise
\begin{equation}
\mathcal L_{\mathrm{Tasks}}+\lambda\mathcal L_{\mathrm{Sparsity}}.
\label{eq:total_loss}
\end{equation}
We apply the same penalty at every layer, leaving the model to learn where to compress.
By gradually increasing $\lambda$ during training, we obtain checkpoints with different compression rates from a single run.

\subsubsection{How do removed frames stay removed?}

At inference, a frame that is pruned or merged into another disappears from the sequence.
During training, however, we keep the tensors fixed in size.
We refer to the positions of removed frames in these tensors as \emph{ghost frames}.
To reproduce the effect of physically removing frames, we need to ensure that ghost frames can neither be attended to nor interfere with subsequent compression decisions.

\paragraph{Cumulative survival weights.}
We track the survival of each frame across encoder layers.
Let $s_j^{(\ell)}\in[0,1]$ denote the survival factor of frame $j$ at layer $\ell$.
For pruning, this is simply its own gate $\alpha_j^{(\ell)}$.
For merging, recall that each group is represented at its final position (\cref{sec:inference}).
Whether position $j$ survives therefore depends on the boundary \emph{after} it, determined by the gate of the next active frame.
We use this gate as $s_j^{(\ell)}$, setting $s_j^{(\ell)}=1$ for the last active frame.

We define the cumulative survival weight as
\begin{equation}
\Gamma_j^{(0)}=1,\qquad
\Gamma_j^{(\ell)}=\Gamma_j^{(\ell-1)}s_j^{(\ell)}.
\label{eq:cumulative_alpha}
\end{equation}
Once a frame is removed, its cumulative weight remains zero, irrespective of the gates predicted at subsequent layers.
\citet{decao2020diffmask} used a similar product of gates across layers for input attribution in DiffMask.

\paragraph{Attention.}
To prevent attention to previously removed frames, we add $\log\Gamma_j^{(\ell-1)}$ to the attention logits for key $j$ in layer $\ell$.
This is equivalent to multiplying the unnormalised attention weights by the cumulative survival weights.
Ghost frames thus receive no attention, while intermediate survival weights reduce a frame's contribution before normalisation.
We apply the same bias at inference and use the final survival weights in the decoder.

\paragraph{Merging.}
Masking attention alone is insufficient for merging.
Consider again the example in \cref{fig:diagram_inference_merging}.
After frames $5$ and $6$ have been merged, positions $4$ and $6$ become neighbours at inference.
During training, however, position $5$ still separates them.

Suppose the model decides to merge the representations at positions $4$ and $6$ in the next layer.
Assigning zero weight to position $5$ excludes it from their average.
However, if its gate is open, it still starts a new group, preventing positions $4$ and $6$ from being merged.

We therefore use the cumulative survival weights as the merging weights in \cref{eq:inference_merge}, $w_t=\Gamma_t^{(\ell-1)}$, and additionally set the boundary gates of ghost frames to zero.
The running average then passes unchanged across any number of ghost frames, just as if these positions had been removed.
We give the recurrence and details of the gate parameterisation in \cref{app:compression_details}.

\begin{table*}[ht!]
\caption{Task performance and inference speed at different levels of mean encoder sparsity.
Bold indicates the best result for each metric within each model and sparsity level.
We evaluate speech translation only on Whisper-small.}
\label{tab_results_neuron}
\centering
\small
\setlength{\tabcolsep}{3pt}
\begin{tabular*}{\textwidth}{@{\extracolsep{\fill}}c l r r r r r r r@{}}
\toprule
 & & \multicolumn{4}{c}{\textbf{Whisper-small}} & \multicolumn{3}{c}{\textbf{Qwen3-ASR}} \\
\cmidrule(lr){3-6}\cmidrule(l){7-9}
\textbf{Sparsity} & \textbf{Method}
 & WER (\%)$\downarrow$ & BLEU$\uparrow$ & TTFT (ms)$\downarrow$ & RTFx$\uparrow$
 & WER (\%)$\downarrow$ & TTFT (ms)$\downarrow$ & RTFx$\uparrow$ \\
\midrule
0\%                    & Original     & 16.68 & 27.17 & 396.64 & 249.15 & 9.66 & 201.99 & 299.13 \\
\midrule
\multirow{4}{*}{10\%}  & LayerDrop    & 19.16 & 26.84 & 371.48 & 276.57 & 11.15 & 201.03 & 296.77 \\
                       & A-ToMe       & 14.05 & 29.87 & 106.56 & 635.11 & 10.27 & 176.71 & 319.71 \\
                       & Pruning      & \textbf{13.45} & \textbf{30.78} & \textbf{97.81} & \textbf{692.55} & \textbf{9.73} & \textbf{151.99} & \textbf{352.41} \\
                       & Merging      & 13.77 & 30.40 & 98.86 & 680.23 & 9.97 & 161.51 & 324.23 \\
\midrule
\multirow{4}{*}{20\%}  & LayerDrop    & 20.98 & 25.78 & 342.80 & 284.88 & 14.47 & 197.94 & 291.04 \\
                       & A-ToMe       & 13.95 & 30.06 & 94.37 & 721.67 & 11.93 & 159.41 & 337.17 \\
                       & Pruning      & 13.97 & \textbf{30.59} & \textbf{89.98} & \textbf{754.61} & 11.60 & \textbf{121.95} & \textbf{349.97} \\
                       & Merging      & \textbf{13.83} & 30.52 & 91.84 & 716.02 & \textbf{10.13} & 162.12 & 317.53 \\
\midrule
\multirow{5}{*}{30\%}  & LayerDrop    & 31.23 & 18.40 & 287.37 & 270.66 & 15.41 & 196.08 & 291.92 \\
                       & Distillation & 18.78 & 26.84 & 286.69 & 295.35 & 13.79 & 192.52 & 306.42 \\
                       & A-ToMe       & 14.20 & 29.55 & 85.43 & 757.81 & 15.39 & 140.35 & 337.92 \\
                       & Pruning      & 14.58 & 29.86 & \textbf{78.68} & \textbf{813.35} & 11.81 & \textbf{119.79} & \textbf{377.20} \\
                       & Merging      & \textbf{13.95} & \textbf{30.78} & 85.82 & 749.01 & \textbf{10.37} & 156.22 & 341.54 \\
\midrule
\multirow{5}{*}{40\%}  & LayerDrop    & 47.29 & 10.73 & 257.00 & 217.25 & 22.90 & 193.22 & 288.04 \\
                       & Distillation & 20.58 & 25.47 & 257.36 & 299.34 & 15.54 & 190.77 & 303.61 \\
                       & A-ToMe       & 14.92 & 29.07 & 74.29 & 816.39 & 22.35 & 121.33 & 388.01 \\
                       & Pruning      & 15.02 & 29.73 & \textbf{68.82} & \textbf{832.91} & 13.74 & \textbf{106.99} & \textbf{412.46} \\
                       & Merging      & \textbf{14.42} & \textbf{30.42} & 77.81 & 743.46 & \textbf{11.71} & 147.63 & 351.02 \\
\midrule
\multirow{5}{*}{50\%}  & LayerDrop    & 48.91 & 10.54 & 228.15 & 247.47 & \multicolumn{3}{c}{\multirow{5}{*}{\emph{-}}} \\
                       & Distillation & 23.54 & 23.42 & 228.41 & 308.31 & \multicolumn{3}{c}{} \\
                       & A-ToMe       & 16.24 & 28.17 & 64.15 & 865.55 & \multicolumn{3}{c}{} \\
                       & Pruning      & 15.82 & 29.35 & \textbf{60.17} & \textbf{901.84} & \multicolumn{3}{c}{} \\
                       & Merging      & \textbf{15.10} & \textbf{29.91} & 69.71 & 788.49 & \multicolumn{3}{c}{} \\
\bottomrule
\end{tabular*}
\end{table*}

\section{Experimental Setup}
\label{sec_exp_setup}

\paragraph{Tasks and models.}
We use a four-language subset of CoVoST~2 \citep{wang21s_interspeech}.
We evaluate Whisper-small \citep{Radford2022RobustSR} and Qwen3-ASR \citep{Team2026Qwen3ASRTR} on ASR in English, German, French and Italian.
For Whisper-small, we also evaluate speech translation from German, French and Italian into English.
A single Whisper-small model is fine-tuned and evaluated on both tasks.

Whisper-small ($240$M parameters) has $12$ encoder layers ($D{=}768$) and Qwen3-ASR ($0.6$B parameters) has $18$ ($D{=}896$).
Whisper's decoder attends to the encoder outputs via cross-attention, while Qwen3-ASR prepends speech tokens to the text sequence.

\paragraph{Baselines.}
To assess the benefit of learning which frames to merge, we compare with \emph{A-ToMe} \citep{li23i_interspeech}.
At each layer, it merges a prescribed fraction of frames by selecting disjoint pairs of adjacent frames with the highest cosine similarity between their attention keys.
We also compare with two ways of reducing encoder depth.
\emph{LayerDrop} \citep{Fan2020Reducing} randomly skips layers during training and removes selected layers at inference.
For \emph{Distillation}, we adapt Distil-Whisper \citep{Gandhi2023DistilWhisperRK} to train a shallower encoder under the supervision of the full model.
We also use the original pre-trained model as a reference to evaluate the performance degradation introduced by each compression method.

\paragraph{Training.}
We use the same training data for all compression methods and fine-tune for five epochs.
For pruning and merging, we gradually increase the sparsity coefficient $\lambda$ from $0$ to $2$.
This gives us checkpoints at different sparsity levels from a single run per model and policy.
We select the best checkpoint at each level on a small validation set.
We provide further training details in \cref{app:training_details}.

\paragraph{Mean encoder sparsity.}
We compare methods at approximately the same mean encoder sparsity.
For each utterance, we compute the fraction of its original non-padding frames, removed up to and including layer $\ell$, then average over all $L$ layers and utterances.
Thus, the earlier a frame is removed, the more it contributes to sparsity.
For depth reduction, we count all frames as absent in omitted layers and present in retained layers, so sparsity is simply the fraction of layers removed.
Equal mean sparsity need not imply equal computation or latency.

\paragraph{Task performance.}
We use greedy decoding on the CoVoST~2 test set and report word error rate (WER) for ASR and BLEU for translation.
We average scores across source languages, giving each language equal weight.

\paragraph{Inference speed.}
We measure time to first token (TTFT) from the start of audio encoding until the decoder generates the first output token.
The inverse real-time factor (RTFx) is the ratio of audio duration to the total time spent encoding the audio and greedily decoding the full output.
We measure both on a single NVIDIA H100 GPU with a batch size of~$32$.

The original Whisper model processes audio padded to $30$ seconds, whereas our pruning and merging models process only non-padding frames.
Their speedups over uncompressed Whisper therefore include the savings from avoiding this padding.
Qwen3-ASR has no fixed input window.

\section{Main Results}
\label{sec_results}

\Cref{tab_results_neuron} summarizes task performance and inference speed at different mean encoder sparsity rates ($10\%$ to $50\%$ for Whisper-small and $10\%$ to $40\%$ for Qwen3-ASR).
For LayerDrop, these rates correspond approximately to dropping $1$, $2$, $4$, $5$, and $6$ of the $12$ encoder layers of Whisper-small, and $2$, $4$, $5$, and $7$ of the $18$ encoder layers of Qwen3-ASR, at inference time.
Our approach instead retains all encoder layers and progressively shortens the frame sequence.

At comparable mean encoder sparsity, Merging and Pruning outperform both depth-reduction baselines on all tasks.
On Whisper-small, Merging and Pruning achieve better WER and BLEU than the uncompressed model across all sparsity levels.
In contrast, LayerDrop leads to a sharp performance drop, with WER reaching almost three times its original value at $50\%$ sparsity.
Distillation is more stable, but still fails to recover the task performance of the original model.
On Qwen3-ASR at $40\%$ sparsity, WER rises from $9.66\%$ to $11.71\%$ with Merging and $13.74\%$ with Pruning, compared with $15.54\%$ for Distillation and $22.90\%$ for LayerDrop.

On Whisper-small, A-ToMe performs similarly to the learned policies at low sparsity, but falls further behind Merging at higher sparsity levels.
Merging outperforms A-ToMe in both WER and BLEU at every sparsity level, while Pruning achieves comparable WER and consistently higher BLEU.
The gap is far larger on Qwen3-ASR, where A-ToMe degrades sharply beyond $20\%$ sparsity, reaching a WER of $22.35\%$ at $40\%$ sparsity.

At $10\%$ sparsity, Pruning achieves the best task performance on both models.
Merging achieves lower WER than Pruning on both models from $20\%$ sparsity onwards and higher BLEU from $30\%$ onwards.
This suggests that aggregating representations helps preserve information at higher compression rates.
The overall sparsity--performance trade-off for all methods is shown in \cref{fig:pareto_whisper,fig:pareto_qwen3asr}, and per-language results, which follow the same patterns, are reported in \cref{tab_results_per_language} in the appendix.

\begin{figure}[ht]
    \centering
    \includegraphics[width=0.9\columnwidth]{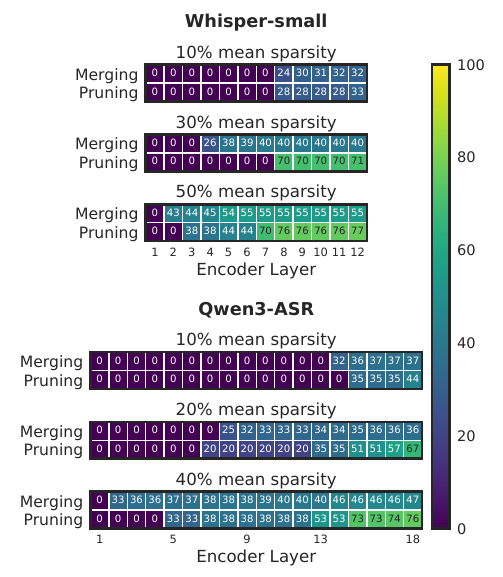}
    \caption{Layerwise sparsity in Whisper-small (top) and Qwen3-ASR (bottom) under Pruning and Merging at different mean sparsity rates. Numbers and color intensity indicate the cumulative percentage of frames removed up to each layer. Compression shifts to earlier layers as sparsity increases. At the highest sparsity levels, Merging starts earlier, while Pruning removes more frames by the final layer.}
    \label{fig:layerwise_sparsity}
\end{figure}

Compression also substantially reduces inference latency (\cref{tab_results_neuron}).
Shortening the frame sequence reduces TTFT more than reducing encoder depth. One reason is that frame compression also shortens the input to the decoder.
On Qwen3-ASR at $40\%$ sparsity, Merging and Pruning reduce TTFT by $27\%$ and $47\%$, respectively, compared with $4\%$ for LayerDrop and $6\%$ for Distillation.
On Whisper-small at $50\%$ sparsity, Merging and Pruning reduce TTFT by $82\%$ and $85\%$, respectively, though these gains include savings from avoiding padding (\cref{sec_exp_setup}).
At these sparsity levels, Pruning achieves $1.38\times$ the throughput of the uncompressed model on Qwen3-ASR and $3.62\times$ on Whisper-small, compared with at most $1.24\times$ for Distillation.
At the highest sparsity level for each model, LayerDrop has slightly lower throughput than the uncompressed model (RTFx of $247$ vs.\ $249$ on Whisper-small and $288$ vs.\ $299$ on Qwen3-ASR), because it generates longer outputs.
Pruning consistently achieves lower TTFT and higher RTFx than Merging, mainly because it passes shorter sequences to the decoder (\cref{fig:layerwise_sparsity}).
At nearly equal mean sparsity, merging adds at most about $2.5$\,ms per batch to encoding.

Mean encoder sparsity measures the average reduction in processed frames across layers, but does not fully capture inference costs.
In particular, models with similar mean sparsity may produce different final encoder output lengths, affecting the computation required by the decoder.
Our uniform sparsity penalty does not directly optimize these costs.
A latency-aware objective, accounting separately for encoder computation, decoder prefill, and autoregressive decoding, is a possible direction for future work.

\section{Analysis}
\label{sec_analysis}

\begin{figure*}[ht!]
    \centering
    \includegraphics[width=0.8\textwidth]{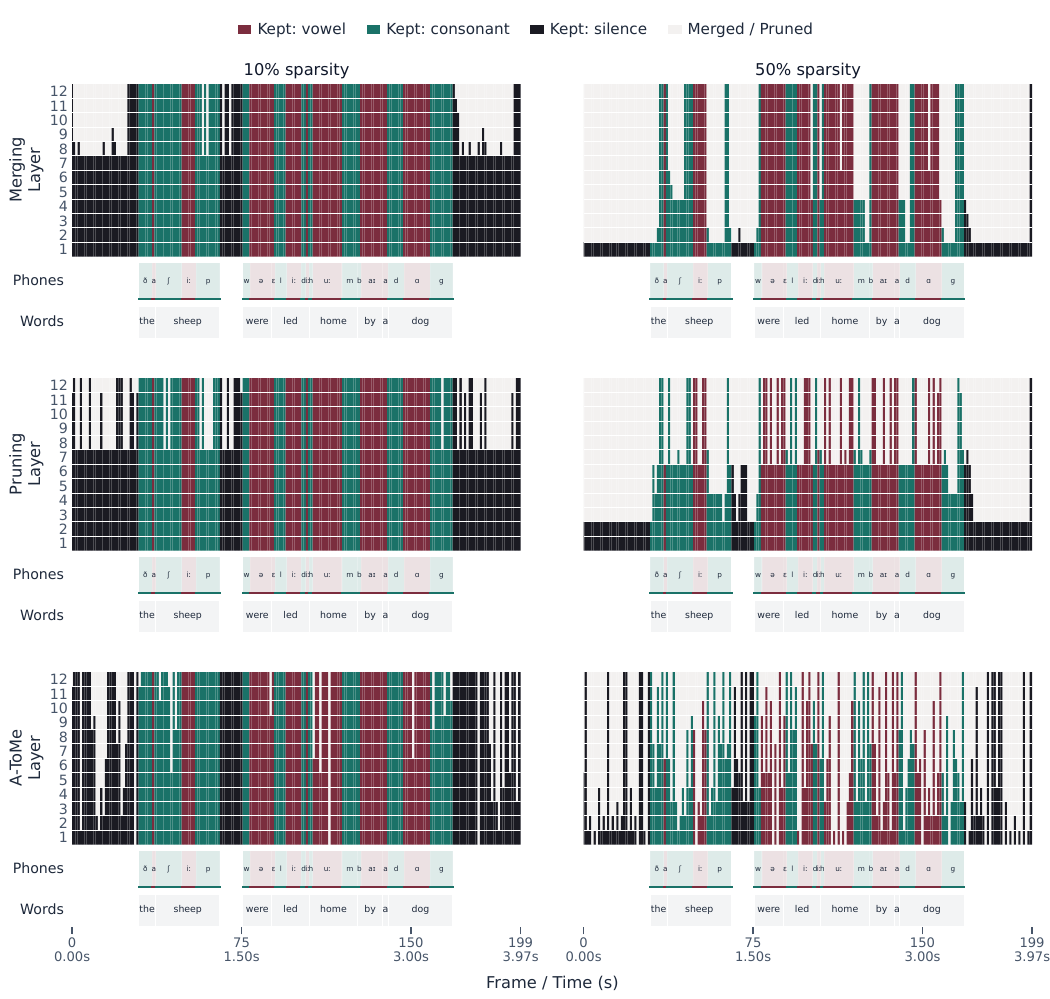}
    \caption{Audio frame retention across encoder layers in Whisper-small for an English utterance under Merging (top), Pruning (middle), and A-ToMe (bottom) at different sparsity rates. Frames are annotated with their corresponding words and phones.}
    \label{fig:qualitative_dyn_whisper_small_ex036024_en}
\end{figure*}

\begin{figure}[ht]
    \centering
    \includegraphics[width=0.8\columnwidth]{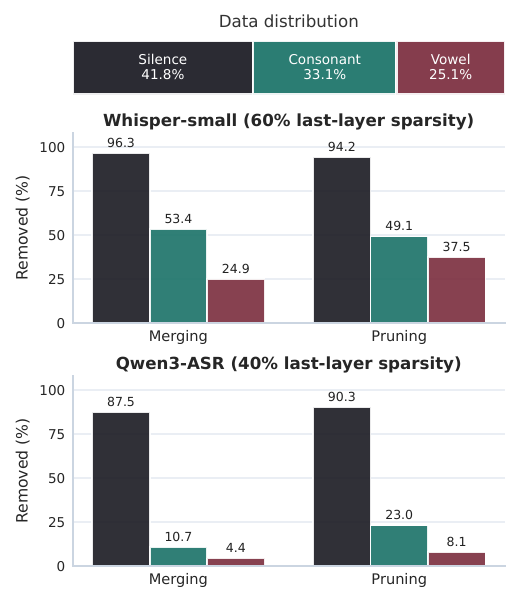}
    \caption{Frame removal rates by phonetic category (silence, consonant, vowel) under Pruning and Merging on the English test set, for checkpoints selected at $60\%$ (Whisper-small) and $40\%$ (Qwen3-ASR) final-layer sparsity. The top track shows the phonetic composition of the test set.}
    \label{fig:removal_rate_by_category}
\end{figure}

\paragraph{Emergent layerwise sparsity.}
Our training objective (\cref{eq:sparsity_loss}) applies a uniform sparsity penalty across layers, without prescribing where compression should occur.
In both models, compression generally shifts to earlier layers as sparsity increases (\cref{fig:layerwise_sparsity}).
Pruning often removes many frames in a single layer, while Merging tends to start earlier.
For example, at $30\%$ mean sparsity in Whisper-small, Pruning removes no frames in the first seven layers and $70\%$ of the original frames in layer~$8$ alone.
Merging starts in layer~$4$ and has removed $40\%$ of frames by the final layer.
Merging may allow earlier compression because each frame still contributes to the group representation.

At $50\%$ mean sparsity in Whisper-small, Pruning removes $77\%$ of frames by the final layer, compared with $55\%$ for Merging.
On Qwen3-ASR at $40\%$ mean sparsity, the corresponding figures are $76\%$ and $47\%$.
The shorter sequences passed to the decoder explain most of the latency gap between Pruning and Merging (\cref{sec_results}).

\paragraph{Qualitative example.}
\Cref{fig:qualitative_dyn_whisper_small_ex036024_en} shows frame retention across all $12$ encoder layers of Whisper-small for ``\emph{The sheep were led home by a dog}'' at $10\%$ and $50\%$ mean sparsity.
We use Montreal Forced Aligner \citep{mcauliffe17_interspeech} to align each English test utterance with its reference transcript, obtaining the start and end times of each phone and word.
Retained positions are colored according to whether they align with silence, a consonant, or a vowel.

Both learned policies preferentially remove silence in this example, consistent with observations by \citet{Someki2025ContextDrivenDP} for frame skipping.
At $10\%$ sparsity, both start compressing at layer~$8$, removing mostly silence and retaining all vowel frames.
At $50\%$ sparsity, both policies remove most silence frames within the first few layers.
Many consonant-associated frames are also removed, while vowel-associated frames tend to survive longer.
For example, in \emph{sheep}, Merging retains all positions aligned with the vowel through the final layer but removes most of those aligned with the final /p/.
A-ToMe compresses gradually across layers and removes frames from all three categories even at $10\%$ sparsity.

\paragraph{Which frames are removed?}
In text encoders, \citet{zhang2021sparsifying} found that function words and punctuation were pruned most frequently.
For speech, we examine removal rates by phonetic category across the English test set (\cref{fig:removal_rate_by_category}).
Non-padded frames comprise $41.8\%$ silence, $33.1\%$ consonants, and $25.1\%$ vowels.
Since we are interested in the positions that reach the decoder, we select checkpoints with similar \emph{final-layer} sparsity within each model ($60\%$ for Whisper-small and $40\%$ for Qwen3-ASR on the validation set).
In both models, Merging and Pruning remove silence frames most frequently, followed by consonant frames and then vowel frames.
For example, in Whisper-small, Merging removes $96.3\%$ of silence frames, $53.4\%$ of consonant frames and only $24.9\%$ of vowel frames.

Heavy compression of silence is consistent with its expected acoustic redundancy.
More surprisingly, both policies remove consonant frames more frequently than vowel frames.
If compression were driven primarily by local acoustic redundancy, we might expect the opposite, since vowels tend to change more slowly over time.

Consider again the final /p/ in \emph{sheep}.
Before the encoder removes a frame aligned with /p/, self-attention may already have distributed information about the consonant across other frames.
Furthermore, a merged representation may combine frames associated with different phones, even though it is retained at the position of only one of them.
Thus, the analysis tells us which temporal positions survive, but leaves open how much information about each phone is preserved.

\paragraph{Comparison with human listeners.}
The preference for retaining vowel-associated frames resembles findings from human speech perception.
In sentence recognition experiments, listeners recognize substantially more words when vowels rather than consonants are preserved \citep{cole1996contribution,kewleyport2007contribution}.
This advantage is less clear for isolated words, where consonants can be equally or more informative \citep{owren2006relative,fogerty2012relative}.

Several explanations have been proposed for the vowel advantage, including vowel duration, acoustic intensity, formant transitions, and sentence-level linguistic context \citep{kewleyport2007contribution,fogerty2009perceptual,fogerty2012role}.
Some of these factors may also influence our models.
In the listening experiments, however, listeners never hear the missing segments. Our encoders process all frames through at least one self-attention layer before removing any of them.

\section{Conclusion}

We introduced a method for learning which frames to prune or merge in pretrained speech encoders and when to do so.
During training, we track which frames survive across layers and which become neighbours.
At comparable mean encoder sparsity, both policies achieve lower WER, higher BLEU and lower latency than the depth-reduction baselines.
Learned merging also consistently outperforms similarity-based merging on both tasks.
Pruning is faster, while merging generally preserves task performance better at higher compression rates.
Merging tends to start earlier in the encoder, whereas pruning often removes many frames in a single layer.
On the English test set, both policies compress silence heavily and retain vowel frames more often than consonant frames.
An open question is how much information about a consonant is already available in other frames by the time its own frames are removed.


\section*{Impact Statement}
Speech recognition systems can perform differently across dialects and speaker groups \citep{tatman-2017-gender,2020_Koenecke}. Frame compression may amplify such differences by removing representations important for particular accents, dialects, or speaking styles. We have not evaluated these effects, and good aggregate performance does not establish that compressed models are suitable for any particular application. Deployment would require evaluation across relevant speaker populations and conditions, especially in applications where recognition errors may cause harm.

\ificmlshowauthors
\section*{Acknowledgements}
This research was supported by the Dutch Research Council (NWO Vici grant VI.C.212.053) and the Netherlands Organization for Scientific Research (NWO), through the National Research Agenda project ``InDeep: Interpreting Deep Learning Models for Text and Sound'' (NWA-ORC NWA.1292.19.399). 
We thank SURF (\url{www.surf.nl}) for the support in using the National Supercomputer Snellius. 
\fi

\bibliography{references}
\bibliographystyle{icml2027}

\appendix
\section{Appendix}

\subsection{Frame compression details}
\label{app:compression_details}

\paragraph{Gate parameterisation.}
As in Dynamic Memory Compression (DMC) \citep{pmlr-v235-nawrot24a}, we derive the gate score from an existing representation and implement merging with a running weighted average.
We use the last dimension of the post-attention residual and sample
\begin{equation}
\begin{aligned}
g_t^{(\ell)}&=\mathbf r_t^{(\ell)}[D],\\
\alpha_t^{(\ell)}&\sim\mathrm{HardConcrete}(g_t^{(\ell)}+c,\beta).
\end{aligned}
\label{eq:alpha}
\end{equation}
The offset $c>0$ initially favours retaining frames and $\beta$ controls the temperature.
For stretching constants $\gamma=-0.1$ and $\zeta=1.1$, the Hard Concrete distribution \citep{louizos2018learning} gives the following probability of a nonzero gate
\begin{equation}
P(\alpha_t^{(\ell)}>0\mid\mathbf r_t^{(\ell)})=\sigma\left(g_t^{(\ell)}+c-\beta\log\frac{-\gamma}{\zeta}\right),
\end{equation}
where $\sigma$ is the sigmoid.
At inference, we use the deterministic gate
\begin{equation}
\alpha_{t,\mathrm{det}}^{(\ell)}
=\mathrm{clip}_{[0,1]}\!\left((\zeta-\gamma)\sigma(g_t^{(\ell)}+c)+\gamma\right).
\end{equation}
This can yield intermediate values as well as exact zeros and ones.
We retain the attention bias
\begin{equation}
M_j^{(\ell)}=\log\Gamma_j^{(\ell-1)}
\label{eq:cumulative_mask}
\end{equation}
for surviving frames, including those with fractional weights.
We apply $M^{(L+1)}$ to the speech positions in the decoder.
For Qwen3-ASR, we preserve the original rotary position indices of the surviving speech tokens and start the text positions after the uncompressed speech sequence.

\paragraph{Pruning.}
At both training and inference time, we scale each frame representation by its gate,
\begin{equation}
\tilde{\mathbf r}_t^{(\ell)}=\alpha_t^{(\ell)}\mathbf r_t^{(\ell)}.
\label{eq:pruning}
\end{equation}

\paragraph{Merging.}
We adapt the recurrence used in DMC by weighting frames according to their survival in earlier layers.
The weight of a frame entering layer $\ell$ is
\begin{equation}
w_t^{(\ell)}=\Gamma_t^{(\ell-1)}.
\label{eq:merging_weights}
\end{equation}
Omitting the layer index, let $z_t$ denote the accumulated weight and $\bar{\mathbf r}_t$ the running average.
At the first active position $t$, we set $z_t=w_t$ and $\bar{\mathbf r}_t=\mathbf r_t$.
At subsequent positions we compute
\begin{equation}
\begin{aligned}
z_t&=(1-\alpha_t)z_{t-1}+w_t,\\
\bar{\mathbf r}_t&=
\frac{(1-\alpha_t)z_{t-1}\bar{\mathbf r}_{t-1}
      +w_t\mathbf r_t}{z_t}.
\end{aligned}
\label{eq:merging}
\end{equation}
At a ghost position, $w_t=0$ and we set $\alpha_t=0$, so $z_t=z_{t-1}$ and $\bar{\mathbf r}_t=\bar{\mathbf r}_{t-1}$.
At inference, we apply the same recurrence to the compacted sequence.
For binary gates this yields the group average in \cref{eq:inference_merge}.
For efficiency, we restrict the recurrence to a sliding window of the $K$ most recent active frames, with $K=16$ for Whisper-small and $K=8$ for Qwen3-ASR.
This truncates the history of groups longer than $K$ without affecting the gates.
During training, we exclude ghost frames from the window to match the $K$-frame context of the compacted sequence at inference.

\subsection{Training and baseline details}
\label{app:training_details}

\paragraph{Training configuration.}
We use AdamW with a constant learning rate of $5 \times 10^{-6}$, weight decay of $0.1$, and gradient clipping at $1$.
Training uses two GPUs with a per-device, length-bucketed batch size of $128$.
For adaptive compression, we set $c=4$ in \cref{eq:alpha} to favour retention initially, and use a Hard Concrete temperature of $0.3$.

\paragraph{Baseline configurations.}
For A-ToMe, we merge disjoint adjacent frame pairs with the highest cosine similarity between their self-attention keys after self-attention at each encoder layer, gradually increasing the per-layer merge ratio from $0$ to $0.2$ during training to obtain checkpoints across sparsity levels.
For LayerDrop, we use a $20\%$ layer-drop probability during training and remove selected encoder layers at inference without further fine-tuning.
For Distillation, student encoder layers are initialized from maximally spaced teacher layers and trained with a weighted combination of KL divergence against the teacher's output distribution and task cross-entropy loss.

\subsection{Pareto curve for Sparsity vs. task performance}
\begin{figure}[ht]
    \centering
    \includegraphics[width=0.7\columnwidth]{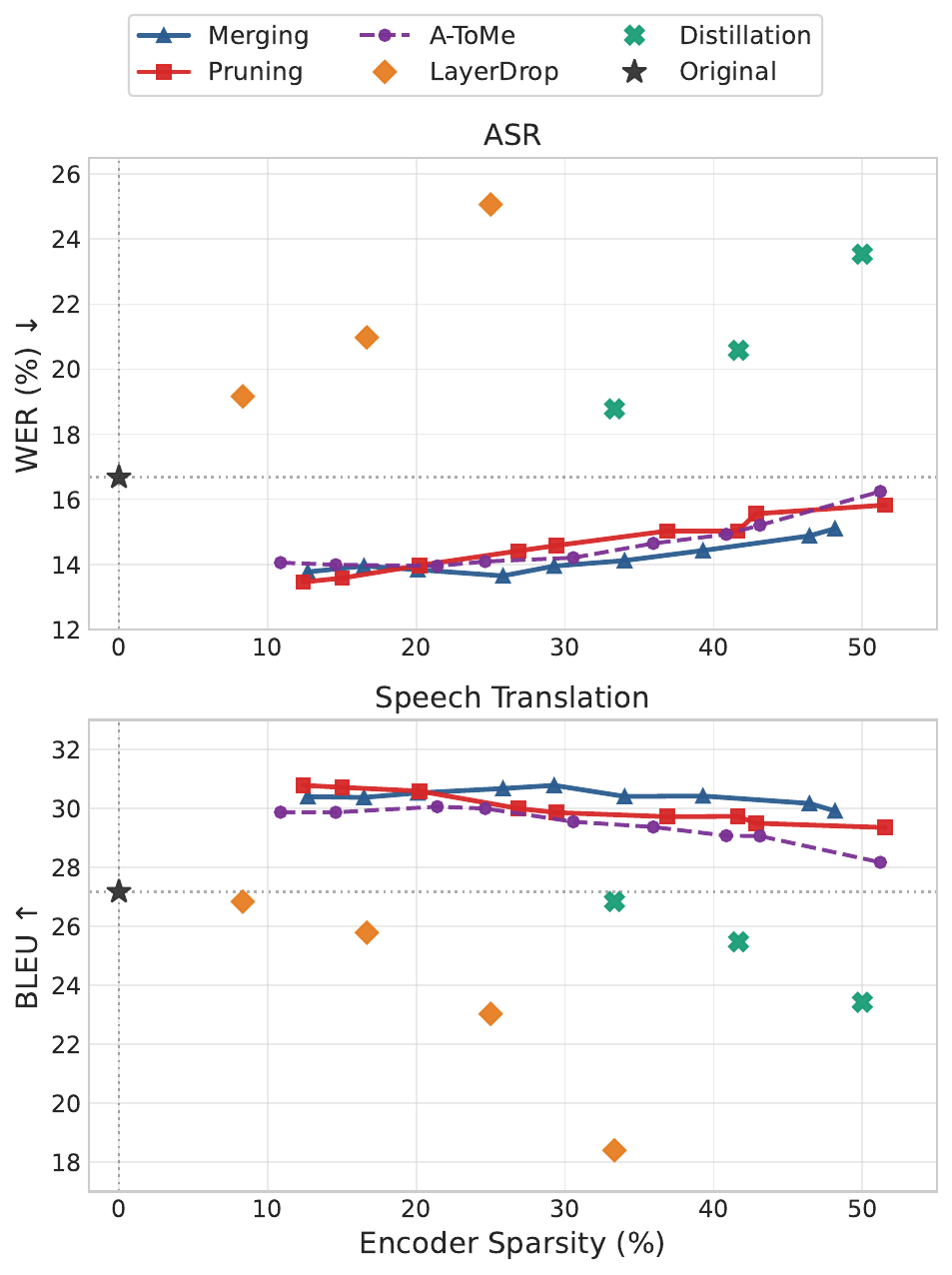}
    \caption{Trade-off between encoder sparsity and task performance on \textbf{Whisper-small} for ASR (WER, top) and Speech Translation (BLEU, bottom). Progressive frame compression (Merging and Pruning) are compared against similarity-based frame compression (A-ToMe) and layerwise compression baselines (LayerDrop and Distillation). Dotted lines mark uncompressed original Whisper-small.}
    \label{fig:pareto_whisper}
\end{figure}

\begin{figure}[ht!]
    \centering
    \includegraphics[width=0.7\columnwidth]{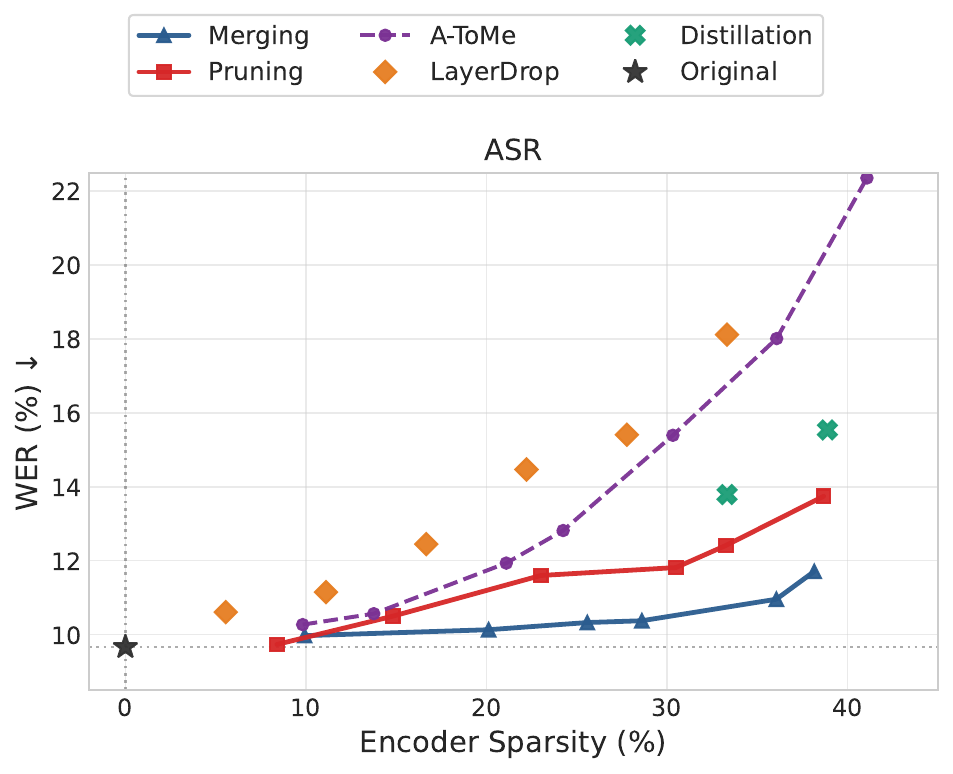}
    \caption{Trade-off between encoder sparsity and task performance on \textbf{Qwen3-ASR} for ASR (WER). Progressive frame compression (Merging and Pruning) are compared against similarity-based frame compression (A-ToMe) and layerwise compression baselines (LayerDrop and Distillation). Dotted lines mark uncompressed original Qwen3-ASR.}
    \label{fig:pareto_qwen3asr}
\end{figure}

\Cref{fig:pareto_whisper,fig:pareto_qwen3asr} visualize the sparsity-performance trade-off for all methods. 
Merging and Pruning outperform the depth-reduction baselines across the full sparsity range, and the advantage of Merging over A-ToMe grows with sparsity.

\subsection{Per-language results}
\Cref{tab_results_per_language} reports task performance per language at two sparsity rates for each model, using the same checkpoints as \cref{tab_results_neuron}.
The trends of the main results hold in every language: Merging and Pruning outperform LayerDrop and Distillation, and Merging achieves the best WER and BLEU in every language.

\begin{table*}[ht]
\caption{Per-language task performance of Whisper-small and Qwen3-ASR on the test set, for the checkpoints in \cref{tab_results_neuron} at $30\%$ and $50\%$ (Whisper-small) and $30\%$ and $40\%$ (Qwen3-ASR) sparsity. WER is reported for ASR in each source language and BLEU for speech translation into English. The scores in \cref{tab_results_neuron} are the unweighted averages over languages. Bold indicates the best value per metric, model family, and sparsity rate.}
\label{tab_results_per_language}
\centering
\resizebox{0.75\textwidth}{!}{%
\begin{tabular}{c l c c c c c c c c}
\toprule
 & & & \multicolumn{4}{c}{\textbf{WER (\%)} $\downarrow$} & \multicolumn{3}{c}{\textbf{BLEU} $\uparrow$} \\
\cmidrule(lr){4-7} \cmidrule(lr){8-10}
\textbf{Model} & \textbf{Method} & \textbf{Sparsity} & \textbf{En} & \textbf{De} & \textbf{Fr} & \textbf{It} & \textbf{De$\to$En} & \textbf{Fr$\to$En} & \textbf{It$\to$En} \\
\midrule
\multirow{13}{*}{Whisper-small} & Original & - & 13.57 & 14.80 & 21.08 & 17.25 & 25.77 & 27.96 & 27.79 \\
\cmidrule{2-10}
 & LayerDrop                & \multirow{5}{*}{30\%} & 32.05 & 28.91 & 25.99 & 37.96 & 17.04 & 23.55 & 14.60 \\
 & Distillation             &                       & 16.16 & 17.99 & 18.90 & 22.07 & 25.03 & 29.95 & 25.54 \\
 & A-ToMe                   &                       & 13.10 & 13.43 & 14.91 & 15.36 & 27.61 & 32.09 & 28.94 \\
 & Pruning                  &                       & 13.55 & 13.97 & 15.20 & 15.60 & 27.76 & 32.65 & 29.16 \\
 & Merging                  &                       & \textbf{12.73} & \textbf{13.30} & \textbf{14.90} & \textbf{14.85} & \textbf{28.65} & \textbf{33.53} & \textbf{30.17} \\
\cmidrule{2-10}
 & LayerDrop                & \multirow{5}{*}{50\%} & 47.13 & 47.12 & 39.94 & 61.44 & 9.35 & 15.72 & 6.54 \\
 & Distillation             &                       & 20.59 & 22.63 & 22.41 & 28.51 & 21.91 & 27.31 & 21.04 \\
 & A-ToMe                   &                       & 15.70 & 15.24 & 16.04 & 17.97 & 26.18 & 31.20 & 27.12 \\
 & Pruning                  &                       & 15.87 & 15.21 & 15.28 & 16.92 & 27.07 & 32.54 & 28.44 \\
 & Merging                  &                       & \textbf{14.71} & \textbf{14.33} & \textbf{15.02} & \textbf{16.33} & \textbf{27.82} & \textbf{32.92} & \textbf{28.99} \\
\midrule
\multirow{13}{*}{Qwen3-ASR} & Original & - & 8.38 & 9.07 & 11.99 & 9.21 & -- & -- & -- \\
\cmidrule{2-10}
 & LayerDrop                & \multirow{5}{*}{30\%} & 14.89 & 15.48 & 14.42 & 16.84 & -- & -- & -- \\
 & Distillation             &                       & 12.67 & 13.39 & 14.25 & 14.83 & -- & -- & -- \\
 & A-ToMe                   &                       & 12.59 & 14.99 & 14.77 & 19.21 & -- & -- & -- \\
 & Pruning                  &                       & 11.08 & 11.59 & 12.13 & 12.44 & -- & -- & -- \\
 & Merging                  &                       & \textbf{9.81} & \textbf{10.00} & \textbf{11.35} & \textbf{10.33} & -- & -- & -- \\
\cmidrule{2-10}
 & LayerDrop                & \multirow{5}{*}{40\%} & 21.64 & 23.75 & 19.50 & 26.70 & -- & -- & -- \\
 & Distillation             &                       & 14.34 & 15.42 & 15.49 & 16.89 & -- & -- & -- \\
 & A-ToMe                   &                       & 17.00 & 22.55 & 20.62 & 29.25 & -- & -- & -- \\
 & Pruning                  &                       & 13.37 & 13.91 & 13.40 & 14.29 & -- & -- & -- \\
 & Merging                  &                       & \textbf{11.51} & \textbf{11.49} & \textbf{12.14} & \textbf{11.69} & -- & -- & -- \\
\bottomrule
\end{tabular}
}
\end{table*}


\end{document}